\ifx\XeTeXversion\undefined\pdfoutput=1\fi
\documentclass[10pt,twocolumn]{article}

\usepackage[letterpaper,top=0.71in,bottom=0.74in,left=0.66in,right=0.66in,columnsep=0.23in]{geometry}
\usepackage[T1]{fontenc}
\usepackage[utf8]{inputenc}
\usepackage{newtxtext,newtxmath}
\usepackage{microtype}
\usepackage{amsmath,mathtools}
\usepackage{booktabs,multirow,tabularx,array}
\usepackage{xcolor}
\usepackage{tikz}
\usetikzlibrary{arrows.meta,positioning,shapes.geometric,calc,fit,backgrounds}
\usepackage{pgfplots}
\pgfplotsset{compat=1.18}
\usepackage[font=small,labelfont=bf]{caption}
\usepackage{enumitem}
\setlist[itemize]{itemsep=1.5pt,topsep=3pt,parsep=0pt,leftmargin=1.35em}
\setlist[enumerate]{itemsep=1.5pt,topsep=3pt,parsep=0pt,leftmargin=1.5em}
\let\oldthebibliography\thebibliography
\renewcommand{\thebibliography}[1]{\oldthebibliography{#1}\setlength{\itemsep}{1.5pt}\setlength{\parskip}{0pt}}
\usepackage{cite}
\usepackage[hidelinks]{hyperref}
\usepackage{url}

\definecolor{ink}{RGB}{30,36,44}
\definecolor{steelblue}{RGB}{38,78,128}
\definecolor{brick}{RGB}{168,62,42}
\definecolor{ash}{RGB}{100,108,118}
\definecolor{panelbg}{RGB}{247,248,250}
\definecolor{accentbg}{RGB}{238,243,249}

\hypersetup{
  pdftitle={Arc-Length Neural Swipe and Tap Decoding Across Alphabetic and Brahmic Keyboards},
  pdfauthor={Mike Sun},
  colorlinks=true,
  linkcolor=steelblue,
  citecolor=steelblue,
  urlcolor=steelblue
}

\title{\Large\bfseries Arc-Length Neural Swipe and Tap Decoding\\Across Alphabetic and Brahmic Keyboards}

\author{
  \textbf{Mike Sun}\\[3pt]
  Acti Team\\[2pt]
  \texttt{https://openacti.com}
}

\date{}

\begin{document}
\maketitle

\begin{abstract}
Neural swipe decoders trained on time-resampled touch streams perform well when touch callbacks arrive evenly, yet mobile event delivery can stall during host-app UI work, bunching samples together. Scaling a single keyboard binary across dozens of scripts also strains compact 1-byte tries once Indic abugidas exceed 64 non-ASCII symbols. We describe a zero-copy \texttt{mmap} C++ keyboard engine supporting tap and swipe input across 91 alphabetic and abugida languages (96 language packs, 180 layouts) within $320\text{ KiB}$ of dirty heap. Building on FUTO Swipe's 2D cosine-basis CTC spatial head, we discard touch timestamps and parameterize trajectories by equispaced arc-length differential geometry in a $1.49\text{ MiB}$ \texttt{FP16} convolutional encoder. In matched-capacity comparisons, temporal resampling retains a $1.25$ percentage-point advantage on low-jitter traces with language context, but an injected $80\text{ ms}$ UI stall lowers its Top-1 accuracy by $1.73$ percentage points ($3.23$ percentage points context-free), whereas arc-length features remain unchanged and reach $93.03\%$ Top-1 across $46,204$ public English test swipes. Separately, reclaiming $90$ UTF-8-disjoint byte codes under a 96-symbol per-pack ceiling preserves 1-byte trie transitions across all packs. On retargeted swipe trajectories for a 48-key Hindi Devanagari layout, the shared encoder achieves $96.01\%$ in-vocabulary Top-3 recall without language-specific retraining.
\end{abstract}

\section{Introduction}
\label{sec:intro}

Consider what happens when a user swipes a word on a phone keyboard while the host messaging app is still scrolling a conversation list. If the host UI thread hitches for $80\text{ ms}$ during a layout or animation pass, several touch events arrive bunched onto a single delayed wakeup tick. To a swipe encoder that resamples $(x, y, t)$ traces at uniform time steps, that delivery hitch resembles a finger coming to a stop mid-chord. Irregular touch timing is common in field logs: in the public FUTO Swipe test set~\cite{miller2026futoswipe}, $52.3\%$ of real-device trajectories contain at least one $\ge 50\text{ ms}$ inter-sample gap, whether from host UI contention, OS event batching, or digitizer cadence variation.

Shipping one keyboard engine across 91 languages (96 compiled packs and 180 layouts) inside a mobile OS extension introduces additional system constraints. Extensions execute out-of-process under low dirty-memory limits, are reclaimed frequently in the background (motivating $<16.6\text{ ms}$ cold-start mounting), and operate without network access during typing. Standard 1-byte search tries keep memory small for European and RTL alphabets, which fit inside 64 non-ASCII letter codes, but Brahmic abugidas require $51$--$90$ distinct non-ASCII intra-word symbols (independent vowels, consonants, dependent \emph{m\=atr\=a} signs, \emph{vir\=ama} joiners, and nasalization marks) and Vietnamese reaches $93$ total letters. Widening trie edges to 16-bit integers increases memory consumption across all language packs, while bundling a second $15$--$20\text{ MiB}$ language model for Romanized Latin-script typing (\emph{transliteration}) roughly doubles pack downloads. Shared C++ maintenance also requires care at this scale: because IEEE-754 floating-point addition is non-associative~\cite{goldberg1991floating}, otherwise unrelated implementation changes for a new script can flip $n$-gram backoff ties in existing languages, and merging two dictionaries for switch-free bilingual typing distorts word priors and leaks capitalization rules across languages.

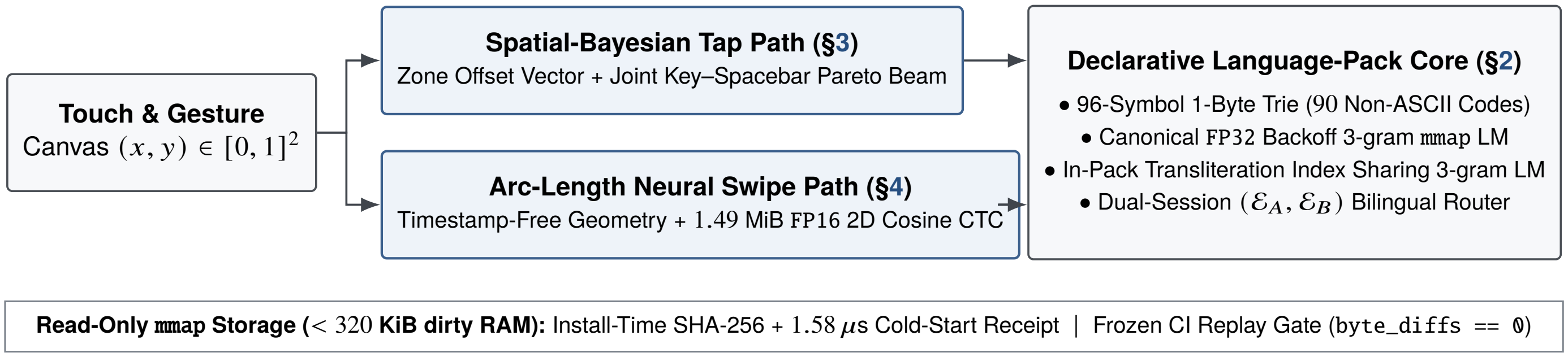
\begin{figure*}[t]
\centering
\resizebox{\textwidth}{!}{%
\begin{tikzpicture}[
    font=\footnotesize\sffamily,
    panel/.style={draw=ink!80, rectangle, rounded corners=1.5pt, line width=0.6pt, align=center, inner sep=4.5pt, fill=panelbg},
    core/.style={draw=steelblue!90, rectangle, rounded corners=1.5pt, line width=0.7pt, align=center, inner sep=4.5pt, fill=accentbg},
    arr/.style={-{Latex[length=2.0mm,width=1.5mm]}, line width=0.6pt, draw=ink!85}
]
  \node[panel, minimum width=2.40cm, minimum height=1.20cm] (in) {\textbf{Touch \& Gesture}\\Canvas $(x, y) \in [0,1]^2$};

  \node[core, right=6.5mm of in, yshift=0.74cm, minimum width=5.45cm, minimum height=1.10cm] (tap) {\textbf{Spatial-Bayesian Tap Path (\S\ref{sec:tap})}\\{\scriptsize Zone Offset Vector + Joint Key--Spacebar Pareto Beam}};

  \node[core, right=6.5mm of in, yshift=-0.74cm, minimum width=5.45cm, minimum height=1.10cm] (glide) {\textbf{Arc-Length Neural Swipe Path (\S\ref{sec:glide})}\\{\scriptsize Timestamp-Free Geometry + $1.49\text{ MiB}$ \texttt{FP16} 2D Cosine CTC}};

  \node[panel, right=6.5mm of tap, yshift=-0.74cm, minimum width=4.50cm, minimum height=2.60cm] (runtime) {\textbf{Declarative Language-Pack Core (\S\ref{sec:runtime})}\\[3pt]{\scriptsize $\bullet$ 96-Symbol 1-Byte Trie ($90$ Non-ASCII Codes)}\\{\scriptsize $\bullet$ Canonical \texttt{FP32} Backoff 3-gram \texttt{mmap} LM}\\{\scriptsize $\bullet$ In-Pack Transliteration Index Sharing 3-gram LM}\\{\scriptsize $\bullet$ Dual-Session $(\mathcal{E}_A, \mathcal{E}_B)$ Bilingual Router}};

  \node[draw=ash!85, rectangle, fill=white, line width=0.5pt, inner xsep=9pt, inner ysep=4pt, anchor=north] (receipt) at ($(in.west |- glide.south)!0.5!(runtime.east |- glide.south)+(0,-4.2mm)$) {\scriptsize \textbf{Read-Only \texttt{mmap} Storage ($<320\text{ KiB}$ dirty RAM):} Install-Time SHA-256 + $1.58\,\mu\text{s}$ Cold-Start Receipt \ $\mid$ \ Frozen CI Replay Gate (\texttt{byte\_diffs == 0})};

  \draw[arr] (in.east) -- ++(3mm,0) |- (tap.west);
  \draw[arr] (in.east) -- ++(3mm,0) |- (glide.west);
  \draw[arr] (tap.east) -| ([xshift=-3mm]runtime.west |- tap.east) -- (runtime.west |- tap.east);
  \draw[arr] (glide.east) -| ([xshift=-3mm]runtime.west |- glide.east) -- (runtime.west |- glide.east);
\end{tikzpicture}%
}
\caption{Engine organization. One compiled C++ binary runs tap decoding, layout-conditioned 2D cosine-basis \texttt{FP16} CTC swipe decoding, Roman transliteration, and isolated dual-session bilingual routing over read-only \texttt{mmap} packs across 91 languages.}
\label{fig:arch}
\end{figure*}

\subsection{Background and Scope}
Probabilistic touch keyboards combine spatial tap distributions with $n$-gram priors~\cite{goodman2002soft,bi2014octopus,weir2014uncertain}, while word-gesture typing evolved from template matching (\textsc{SHARK}$^2$~\cite{kristensson2004shark2,zhai2012wordgesture}) to neural CTC decoders~\cite{graves2006ctc}. Most prior swipe encoders output logits over a fixed 26-key vector, forcing separate retraining for regional layouts. Miller and Kostarevas (\emph{FUTO Swipe}~\cite{miller2026futoswipe}) solved layout coupling by predicting per-frame 2D cosine-basis coefficients over $[0,1]^2$ and evaluating key logits at runtime key centers, using temporally resampled input traces.

We adopt FUTO Swipe's 2D cosine-basis spatial head directly rather than proposing a new spatial projection. Our contributions focus on the input parameterization, controlled empirical diagnostics, and compact runtime design needed to deploy one standalone C++ engine across 91 alphabetic and abugida languages inside a mobile extension (Figure~\ref{fig:arch}). First, we replace timestamped velocity features with Savitzky--Golay differential geometry~\cite{savitzky1964smoothing} over equispaced arc length (\S\ref{sec:glide}) and evaluate matched-capacity encoders across natural timestamp-jitter strata and injected UI stalls (\S\ref{sec:eval_jitter}) to measure both the clean-stream accuracy cost and the stall-resilience benefit of dropping timestamps. Second, we expand non-ASCII single-byte trie capacity from $64$ to $90$ UTF-8-disjoint codes under a 96-symbol per-pack ceiling, preserving 1-byte tries and shared-LM Roman transliteration across all 96 packs (\S\ref{sec:runtime}), and evaluate zero-retraining swipe transfer on real human Latin traces and retargeted Cyrillic, RTL, and 29--48-key Brahmic grids by separating lexicon coverage, Top-3 recall, and Top-1 ranking (\S\ref{sec:eval_cross}). Third, we describe the tap decoder, isolated dual-session bilingual router, and canonical \texttt{FP32} backoff runtime sharing the same binary (\S\ref{sec:tap}).

\section{Single-Byte Language-Pack Runtime}
\label{sec:runtime}

Every language ships as an immutable declarative pack containing an alphabet table, a 1-byte search trie, a backoff $n$-gram model, surface-casing rules, and optional swipe or transliteration indices, loaded by one C++ binary with zero language-specific branches.

\subsection{Read-Only \texttt{mmap} and Install Receipts}
No static trie, $n$-gram table, or neural weight array is copied onto the heap. Build tools emit aligned binary files mounted via \texttt{mmap(PROT\_READ, MAP\_PRIVATE)} with prefix-page prefetching. Because clean file-backed pages stay in the OS virtual memory cache without dirty-page charges, active dirty RAM remains below $320\text{ KiB}$ even for $40\text{ MiB}$ packs.

To catch truncated downloads without hashing tens of megabytes on every keyboard popup, SHA-256 and pointer-bound checks run asynchronously on a background queue when a pack is installed. The installer writes a small receipt storing file metadata, digest, and alphabet signature; subsequent cold starts check the receipt via \texttt{stat} in $1.58\,\mu\text{s}$ before binding pointers.

\subsection{96-Symbol Single-Byte Tries and Transliteration}
Inside the decoder, each script symbol occupies one byte, keeping trie nodes at 20 bytes and making single-character edits plain byte operations.

For standard European and RTL alphabets, up to $64$ non-ASCII letters map onto high bytes (\texttt{0xC0..0xFF}) disjoint from UTF-8 continuation bytes (\texttt{0x80..0xBF}), letting unmapped multi-byte UTF-8 tokens (emojis or foreign words) be detected statelessly in $O(1)$ time while ASCII letters and in-word ASCII punctuation keep their literal bytes (\texttt{0x20..0x7F}). Brahmic and Southeast Asian packs outgrow 64 non-ASCII symbols ($51$ in Tamil, $69$ in Bengali, $80$ in Hindi, Marathi, Malayalam, and Sinhala, $87$ in Khmer, and $90$ in Kashmiri Devanagari), and Vietnamese combines $26$ ASCII base letters with $67$ accented letters ($93$ symbols).

Instead of widening trie edges to 16 bits across all 91 languages, we reclaim the remaining non-continuation byte values. Excluding \texttt{NUL} ($1$ byte), ASCII whitespace ($5$ bytes), printable ASCII/\texttt{DEL} ($96$ bytes), and UTF-8 continuation bytes ($64$ bytes) from the 256-byte space leaves $256 - 166 = 90$ single-byte codes for non-ASCII symbols ($64$ high bytes plus $26$ non-whitespace C0 control bytes). Combining those $90$ codes with literal ASCII bytes under a 96-symbol per-pack ceiling supports up to $90$ non-ASCII symbols plus $6$ ASCII punctuation bytes in non-Latin packs, and up to $96$ mixed ASCII/non-ASCII symbols in dense Latin packs like 93-symbol Vietnamese. All 96 packs retain 1-byte trie transitions and $100\%$ binary backward compatibility. Multi-codepoint Shift-layer ligature keys expand into shared-coordinate stroke sequences, while unspaced Southeast Asian \emph{scriptio continua} packs (Thai, Khmer, Lao, and Myanmar; $72$--$87$ symbols) strip zero-width formatting controls on input and align candidate replacement and 3-gram prediction to Unicode scalar boundaries without inserting trailing spaces.

For South Asian and MENA users who type native scripts in Romanized spelling on a Latin \texttt{ABC} keyboard, each native pack can include a compact \texttt{mmap} transliteration index rather than a separate $15$--$20\text{ MiB}$ language model. The index maps colloquial Latin spellings onto canonical Romanized skeletons to fetch exact, folded, fuzzy, and prefix native-script candidates, then rescores them through the same native-script 3-gram \texttt{mmap} LM used by the native layout.

\subsection{Canonical FP32 Order and Latency Caps}
Because IEEE-754 single-precision addition is non-associative~\cite{goldberg1991floating}, changing the summation order of $n$-gram log-probabilities and backoff weights can flip near-tied candidates. Our backoff reader fixes one evaluation order: matched lower-order log-probability first, followed by backoff penalties ordered strictly from shortest to longest context, matching KenLM's \texttt{FP32} order~\cite{heafield2011kenlm}. Continuous integration requires zero byte differences (\texttt{byte\_diffs == 0}) against frozen word-level replay ledgers whenever shared C++ files change. At runtime, search loops check a monotonic microsecond clock alongside an expansion-step cap and return the best incumbent candidate if a keystroke reaches its time budget.

\section{Tap Arbitration and Bilingual Sessions}
\label{sec:tap}

The same binary handles probabilistic tap decoding and switch-free bilingual typing~\cite{bi2014octopus,weir2014uncertain}.

\subsection{Zone Offset Calibration}
Thumb posture introduces systematic touch drift across screen regions. Before key lookup, the decoder subtracts an online offset vector $\boldsymbol{\delta}_z$ tracked over spatial zones $z \in \mathcal{Z}$ in dimensionless key-pitch and row-height units:
\begin{equation}
  \boldsymbol{\delta}^{(n+1)}_{z} = \operatorname{clamp}\!\left(\boldsymbol{\delta}^{(n)}_{z} + \max\!\left(\frac{1}{n + n_0}, \eta_{\min}\right)\!\big(\mathbf{e}_n - \boldsymbol{\delta}^{(n)}_{z}\big)\right),
  \label{eq:offset}
\end{equation}
updated on word commit from outlier-filtered taps ($\|\mathbf{e}_n\|_\infty < \rho_{\max}$). Key-relative units carry across portrait/landscape rotation and keyboard height changes while persisting only a few floats with no text history.

\subsection{Joint Key--Spacebar Scoring and OOV Mass}
On borderless glass screens, accidental spacebar hits during bottom-row typing and missed spaces between words are common. For non-initial touches near the bottom row, the spacebar competes directly alongside nearby letter keys. Given active trie prefix nodes $\mathcal{N}(w_{1:t})$ after $t$ taps and context $C$, we score extending $\mathcal{N}(w_{1:t})$ by letter $k$ against terminating the word at the current prefix:
\begin{equation}
\begin{aligned}
  S(k; x, y) &= \alpha \ln \max\!\big(P(k \mid w_{1:t}, C), \epsilon\big) \\
             &\quad - \frac{1}{2}\!\left[\left(\frac{\Delta x_k}{\sigma_x}\right)^2 + \left(\frac{\Delta y_k}{\sigma_y}\right)^2\right],
\end{aligned}
\label{eq:spacehit}
\end{equation}
for $k \in \mathcal{K}_{\text{letters}} \cup \{\text{space}\}$, with $\Delta x_{\text{space}} = 0$ along the spacebar's interior width. Beam search explores substitution, transposition, omission, space-split, and space-as-letter arcs while maintaining a Pareto frontier at each trie node so higher-edit states survive only if they improve spatial likelihood.

To stop common dictionary words from overwriting out-of-vocabulary (OOV) names, abbreviations, and partial prefixes, the Bayesian denominator reserves probability mass for an outside-vocabulary hypothesis $H_{\text{out}}$ scored by character phonotactic and prefix-continuation tables. Case variants are pooled into unified case families $\mathcal{F}$ with posterior $P(\mathcal{F} \mid \mathbf{x}, C) = \sum_{h \in \mathcal{F}} P(h \mid \mathbf{x}, C)$ during search before an orthogonal context- and Shift-aware casing table picks the surface form.

\subsection{Isolated Dual-Session Bilingual Mode}
Merging two languages into one trie skews word priors, leaks German-style noun capitalization into partner languages, and triggers spurious diacritics. Bilingual mode instead instantiates two separate monolingual sessions $(\mathcal{E}_A, \mathcal{E}_B)$ for any alphabetic pair, each with its own trie, LM, and user lexicon. Sentence routing tracks committed-word likelihood ratios, while word-level arbitration compares normalized corpus lexical shares $f(w) = \text{count}(w) / \sum_{v} \text{count}(v)$ across diacritic-equivalence groups so valid secondary-language words are not overwritten.

\section{Arc-Length Neural Swipe Decoding}
\label{sec:glide}

Supporting swipe input across 180 alphabetic, Cyrillic, RTL, and Brahmic layouts requires an encoder independent of fixed key grids. Starting from FUTO Swipe's 2D cosine-basis CTC head~\cite{miller2026futoswipe}, we replace timestamp resampling with arc-length differential geometry and execute the encoder in zero-copy \texttt{FP16} ARM NEON.

\subsection{Dropping Timestamps for Arc-Length Geometry}
Time-resampled swipe encoders interpolate raw touches at uniform $\Delta t$ steps to estimate finger speed and acceleration. Genuine corner slowdown is helpful when timestamps are clean, but UI thread stalls of $50$--$200\text{ ms}$ coalesce mid-chord samples onto late wakeup boundaries and mimic corner pauses, while constant-speed test replays omit corner slowdown entirely.

We discard timestamps and resample each raw trace on the $[0,1]^2$ letter canvas to $T$ equispaced points along cumulative 2D Euclidean arc length $s \in [0, S]$. Although arc-length parameterization removes temporal speed $ds/dt$, applying local Savitzky--Golay derivative filters~\cite{savitzky1964smoothing} with respect to the uniform step index $\tau$ recovers clean geometric cues:
\begin{itemize}
  \item Normalized canvas coordinates $(x_\tau, y_\tau) \in [0,1]^2$;
  \item Total-length-scaled tangent $(x'_\tau, y'_\tau)$ and normal bending $(x''_\tau, y''_\tau)$ vectors;
  \item Smoothed chord-step norm $\nu_\tau = \sqrt{x'^2_\tau + y'^2_\tau + \varepsilon}$, encoding total path scale $S$ on straight segments while contracting across sharp corners; and
  \item Bounded signed curvature:
  \begin{equation}
    \kappa_\tau = \operatorname{clamp}\!\left(\frac{x'_\tau y''_\tau - y'_\tau x''_\tau}{x'^2_\tau + y'^2_\tau + \varepsilon},\; -\kappa_{\max},\; \kappa_{\max}\right).
    \label{eq:curvature}
  \end{equation}
\end{itemize}
Because only the ordered sequence of $(x,y)$ coordinates enters these filters, the representation is invariant to timestamp perturbations that preserve the ordered sequence of touch coordinates. It does not compensate for missing or spatially distorted samples if severe system stalls drop intermediate touch events.

\subsection{2D Cosine-Basis FP16 Encoder and Key-Path Beam}
The geometric sequence feeds dilated depthwise-separable 1D convolutional residual blocks with gated linear units, temporal Global Response Normalization (GRN)~\cite{woo2023convnextv2}, and Squeeze-and-Excitation (SE) channel gating~\cite{hu2018senet}, downsampled to $F$ frames. Pointwise weights are stored in IEEE-754 \texttt{FP16} ($1.49\text{ MiB}$ read-only \texttt{mmap}) and multiplied in C++ via register-blocked ARM NEON half-to-single kernels.

The convolutional trunk has no fixed alphabet. At frame $t \in \{1, \dots, F\}$, the head emits $M \times M$ spatial spectral coefficients $\mathbf{c}_t \in \mathbb{R}^{M \times M}$ and a blank-gate logit $g_t \in \mathbb{R}$. Given an active layout with $K$ physical letter-key centers $\{(x_k, y_k)\}_{k=1}^K \subset [0,1]^2$, key $k$'s spatial logit is evaluated on the 2D cosine basis:
\begin{equation}
  z_{t,k} = \sum_{u=0}^{M-1}\sum_{v=0}^{M-1} c_{t,u,v} \cos(u \pi x_k)\cos(v \pi y_k),
  \label{eq:cosine}
\end{equation}
giving frame log-emissions $\log P(\varnothing \mid t) = \log \sigma(-g_t)$ and $\log P(k \mid t) = \log \sigma(g_t) + z_{t,k} - \log \sum_{j=1}^K \exp(z_{t,j})$.

Lexicon-constrained CTC prefix beam search~\cite{graves2006ctc,miller2026futoswipe} runs over an \texttt{mmap} breadth-first key-path prefix tree (collapsing repeated adjacent keys and routing diacritics or Shift-layer letters to dedicated physical keys when present on the layout or to their base-key channels otherwise), followed by 3-gram LM rescoring and same-key-path disambiguation.

\section{Empirical Evaluation}
\label{sec:eval}

We evaluate timestamp-jitter stratification and controlled UI stall injection on the MIT-licensed FUTO Swipe corpus~\cite{miller2026futoswipe}, cross-layout transfer on real human \texttt{FUTO swipe-5} trajectories, cross-script diagnostics on retargeted trajectories over Universal Dependencies (\texttt{UD}) test treebanks~\cite{nivre2020ud}, and single-threaded runtime latency on Apple Silicon (compiled with Apple Clang \texttt{-O3}, warmed cache, monotonic microsecond clock).

\subsection{Timestamp Jitter and UI Stall Experiments}
\label{sec:eval_jitter}

\begin{table}[t]
\centering
\caption{Temporal vs.\ arc-length parameterization on FUTO Swipe. Panel A trains matched-capacity encoders ($120\text{K}$ identical training swipes, 24 epochs, identical seed/decoder) and evaluates on the $4,000$-swipe check split; Panel B runs the production C++ \texttt{FP16} decoder across all $46,204$ blind \texttt{test.jsonl} swipes stratified by timestamp $\mathrm{CV}(\Delta t)$.}
\label{tab:glide_jitter}
\resizebox{\columnwidth}{!}{%
\begin{tabular}{@{}lrrr@{}}
\toprule
\textbf{A. Matched-Capacity Stress ($N{=}4,000$, Ctx / No-Ctx)} & \textbf{Temporal $+t$} & \textbf{Arc-Length} & \textbf{$\Delta$ Ctx (No-Ctx)} \\
\midrule
Low Natural Jitter ($\mathrm{CV} < P_{50}$, $N{=}2,000$)    & $\mathbf{93.85}$ ($91.30$) & $92.60$ ($90.30$) & $-1.25$ ($-1.00$) \\
High Natural Jitter ($\mathrm{CV} \ge P_{90}$, $N{=}400$)     & $88.75$ ($87.25$)          & $\mathbf{88.75}$ ($\mathbf{87.75}$) & $0.00$ ($\mathbf{+0.50}$) \\
All Check Swipes --- Clean Native $t$ ($N{=}4,000$)           & $92.80$ ($90.58$)          & $91.83$ ($89.75$) & $-0.97$ ($-0.83$) \\
$20\text{ Hz}$ Frame-Quantized Scroll ($50\text{ ms}$ quanta) & $92.53$ ($90.40$)          & $91.83$ ($89.75$) & $-0.70$ ($-0.65$) \\
\textbf{Mid-Swipe $80\text{ ms}$ Main-Thread UI Stall}        & $91.07$ ($87.35$)          & $\mathbf{91.83}$ ($\mathbf{89.75}$) & $\mathbf{+0.76}$ ($\mathbf{+2.40}$) \\
Constant-Speed Canonical Form Checks ($14$ cases)             & $13 / 14$                  & $\mathbf{14 / 14}$ & \texttt{USA}$\neq$\texttt{US} \\
Full Schedule + Ranking ($N{=}4,000$: Cap-$+t$ vs.\ Prod)     & $92.58\%$                  & $\mathbf{92.95\%}$ & $\mathbf{+0.37}$ Top-1 \\
\midrule
\textbf{B. Blind Public Test Set (\texttt{test.jsonl})} & \textbf{Swipes} & \textbf{Top-1} & \textbf{Top-3 (IV Top-1)} \\
\midrule
Geometric Trajectory Fitter + 3-gram LM                       & $46,204$ & $91.44\%$ & $95.08\%$ ($94.06\%$) \\
\textbf{2D Cosine \texttt{FP16} CTC + LM (All Test Swipes)}   & $46,204$ & $\mathbf{93.03\%}$ & $\mathbf{96.15\%}$ ($\mathbf{95.69\%}$) \\
\quad Q1 Clean Uniform ($\mathrm{CV}{<}0.16$, $\overline{\Delta t}_{\max}{=}19\text{ms}$) & $11,551$ & $93.50\%$ & $96.97\%$ ($95.31\%$) \\
\quad Q2 Mild Jitter ($0.16{\le}\mathrm{CV}{<}0.42$, $\overline{\Delta t}_{\max}{=}42\text{ms}$) & $11,551$ & $92.91\%$ & $96.08\%$ ($95.51\%$) \\
\quad Q3 Moderate Jitter ($0.42{\le}\mathrm{CV}{<}0.70$, $\overline{\Delta t}_{\max}{=}68\text{ms}$) & $11,551$ & $92.90\%$ & $96.11\%$ ($95.62\%$) \\
\quad Q4 High Jitter ($\mathrm{CV}{\ge}0.70$, $\overline{\Delta t}_{\max}{=}162\text{ms}$) & $11,551$ & $92.80\%$ & $95.44\%$ ($\mathbf{96.34\%}$) \\
\quad Top-10\% Extreme ($\mathrm{CV}{\ge}1.00$, $\overline{\Delta t}_{\max}{=}265\text{ms}$) & $4,621$ & $90.72\%$ & $93.40\%$ ($\mathbf{96.28\%}$) \\
\bottomrule
\end{tabular}%
}
\end{table}

On the $4,000$-swipe check split, our production arc-length model scores $0.37\text{ pp}$ higher than an earlier frequency-capped temporal prototype ($92.95\%$ vs.\ $92.58\%$, about $15$ swipes). Because those two models also differ in training schedule, Table~\ref{tab:glide_jitter}A isolates the input representation by training two matched-capacity encoders on the exact same $120\text{K}$ swipes, epochs, seed, and decoder, varying only temporal versus arc-length resampling.

The matched comparison highlights a clear trade-off. When device timestamps are regular ($\mathrm{CV}(\Delta t) < P_{50}$, mean $\mathrm{CV}=0.19$), genuine corner slowdown gives temporal resampling a $1.25\text{ pp}$ advantage with language context ($1.00\text{ pp}$ context-free). As natural timestamp jitter increases into the top decile ($\mathrm{CV} \ge P_{90}$, mean $\mathrm{CV}=1.48$), that timing advantage disappears with context ($88.75\%$ vs.\ $88.75\%$) and reverses by $0.50\text{ pp}$ context-free ($87.25\%$ vs.\ $87.75\%$).

Controlled timestamp perturbations show how delivery stalls degrade temporal features. Uniform $20$--$30\text{ Hz}$ frame quantization reduces temporal accuracy by only $0.15$--$0.27\text{ pp}$. Injecting a single $80\text{ ms}$ mid-swipe UI stall, however, lowers temporal Top-1 by $1.73\text{ pp}$ with context ($92.80\% \to 91.07\%$) and by $3.23\text{ pp}$ context-free ($90.58\% \to 87.35\%$), falling $2.40\text{ pp}$ behind arc-length geometry ($89.75\%$). Because the coordinate sequence is unchanged, arc-length outputs remain identical ($0.00\text{ pp}$ shift) across these timestamp perturbations and pass $14/14$ constant-speed canonical checks, whereas temporal resampling scores $13/14$ (misrecognizing \texttt{in the usa} as \texttt{US} when the trace crosses \texttt{s} without slowing down).

On the full $46,204$-swipe blind \texttt{test.jsonl} benchmark (where $52.3\%$, or $24,174 / 46,204$, contain at least one $\ge 50\text{ ms}$ inter-sample gap; Table~\ref{tab:glide_jitter}B), the C++ \texttt{FP16} decoder (within $\le 10^{-5}$ of PyTorch) reaches $93.03\%$ overall Top-1 ($95.69\%$ in-vocabulary, $96.15\%$ Top-3). Relative to a geometric trajectory fitter using the same 3-gram LM ($91.44\%$), neural decoding improves Top-1 by $1.59\text{ pp}$ with context and by $2.89\text{ pp}$ context-free ($89.26\% \to 92.15\%$). Across all four natural jitter quartiles ($4 \times 11,551 = 46,204$) and the $\overline{\Delta t}_{\max} = 265\text{ ms}$ extreme-jitter decile, in-vocabulary Top-1 stays between $95.31\%$ and $96.34\%$.

\subsection{Cross-Layout and 48-Key Brahmic Diagnostics}
\label{sec:eval_cross}

\begin{table*}[t]
\centering
\caption{Zero-retraining cross-layout and cross-script swipe diagnostics using one shared $1.49\text{ MiB}$ \texttt{FP16} 2D cosine-basis encoder paired with each pack's 1-byte \texttt{mmap} trie and 3-gram LM. Separating dictionary coverage (\textbf{In-Vocab}), 3-slot candidate-bar entry (\textbf{Top-3 Recall}), and first-choice accuracy (\textbf{No-Ctx / Ctx Top-1}) distinguishes lexical OOV limits from spatial recognition and LM ranking.}
\label{tab:cross_script}
\resizebox{\textwidth}{!}{%
\begin{tabular}{@{}llrrrrrr@{}}
\toprule
\textbf{Evaluation Tier / Language \& Physical Layout} & \textbf{Pack Trie} & \textbf{Keys ($K$)} & \textbf{Swipes ($N$)} & \textbf{In-Vocab} & \textbf{No-Ctx Top-1} & \textbf{Ctx Top-3 Recall (In-Vocab)} & \textbf{Ctx Top-1 (In-Vocab)} \\
\midrule
\multicolumn{8}{@{}l}{\emph{A. Real Human Finger Trajectories on Public \texttt{FUTO swipe-5} Layouts (Zero Per-Language Encoder Retraining)}} \\
Spanish QWERTY (\texttt{es}, dedicated \texttt{\~n} key; Geom.\ $90.25\%$)   & 33-sym 1B & $27$ & $933$   & $99.25\%$ & $89.82\%$ & $\mathbf{96.57\%}$ ($97.30\%$) & $\mathbf{93.03\%}$ ($93.74\%$) \\
French AZERTY (\texttt{fr}, \texttt{\oe/\ae} expansion; Geom.\ $90.84\%$)    & 43-sym 1B & $26$ & $1,234$ & $98.22\%$ & $86.39\%$ & $\mathbf{96.76\%}$ ($98.51\%$) & $\mathbf{92.22\%}$ ($93.89\%$) \\
French QWERTY (\texttt{fr}, regional variant; Geom.\ $84.47\%$)              & 43-sym 1B & $26$ & $219$   & $97.72\%$ & $84.02\%$ & $\mathbf{94.52\%}$ ($96.73\%$) & $\mathbf{89.95\%}$ ($92.06\%$) \\
German QWERTZ (\texttt{de}, folded umlauts, zero \texttt{de} tuning)         & 30-sym 1B & $26$ & $1,399$ & $96.07\%$ & $85.28\%$ & $\mathbf{93.85\%}$ ($97.69\%$) & $\mathbf{88.56\%}$ ($92.19\%$) \\
German High-Density (\texttt{de}, dedicated \texttt{\"a/\"o/\"u} keys, $11{\times}3$) & 30-sym 1B & $29$ & $2,527$ & $95.96\%$ & $82.79\%$ & $\mathbf{91.37\%}$ ($95.22\%$) & $\mathbf{85.67\%}$ ($89.28\%$) \\
\midrule
\multicolumn{8}{@{}l}{\emph{B. Cross-Script Non-Latin \& High-Density Brahmic Abugidas (\texttt{UD} Held-Out Test Sets~\cite{nivre2020ud} + Calibrated Human Motor-Noise Retargeting)}} \\
English QWERTY (\texttt{en\_ewt}, motor-noise calibration control)           & 26-sym 1B & $26$ & $1,500$ & $98.87\%$ & $91.33\%$ & $97.27\%$ ($98.38\%$)          & $93.20\%$ ($94.27\%$) \\
Russian Cyrillic (\texttt{ru\_gsd}, $11{\times}3$ dense Cyrillic grid)       & 33-sym 1B & $31$ & $1,500$ & $90.93\%$ & $76.07\%$ & $\mathbf{85.80\%}$ ($94.35\%$) & $\mathbf{78.00\%}$ ($85.78\%$) \\
Arabic RTL (\texttt{ar\_padt}, $11{\times}3$ unvocalized proclitic tokens)   & 36-sym 1B & $31$ & $1,500$ & $87.47\%$ & $60.33\%$ & $\mathbf{76.80\%}$ ($87.80\%$) & $\mathbf{65.20\%}$ ($74.54\%$) \\
Hindi Devanagari Dual-Layer (\texttt{hi\_hdtb}, Shift-folded mobile grid)    & 80-sym 1B & $30$ & $1,500$ & $98.60\%$ & $79.80\%$ & $\mathbf{94.80\%}$ ($96.15\%$) & $\mathbf{85.93\%}$ ($87.15\%$) \\
\textbf{Hindi Devanagari High-Density (\texttt{hi\_hdtb}, unshifted $12{\times}4$ grid)} & \textbf{80-sym 1B} & $\mathbf{48}$ & $\mathbf{1,500}$ & $\mathbf{98.60\%}$ & $\mathbf{78.93\%}$ & $\mathbf{94.67\%}$ ($\mathbf{96.01\%}$) & $\mathbf{85.33\%}$ ($\mathbf{86.55\%}$) \\
Bengali Brahmic Abugida (\texttt{bn\_bru}, 69-symbol pack alphabet)          & 69-sym 1B & $29$ & $247$   & $95.95\%$ & $81.78\%$ & $\mathbf{93.12\%}$ ($97.05\%$) & $\mathbf{83.40\%}$ ($86.92\%$) \\
Tamil Brahmic Abugida (\texttt{ta\_ttb}, agglutinative Dravidian inflections)& 51-sym 1B & $30$ & $1,470$ & $79.59\%$ & $68.71\%$ & $\mathbf{75.99\%}$ ($\mathbf{95.47\%}$) & $\mathbf{69.46\%}$ ($\mathbf{87.27\%}$) \\
\bottomrule
\end{tabular}%
}
\end{table*}

While the runtime supports 91 languages, empirical swipe evaluation is divided into real human trajectories on regional Latin layouts (Table~\ref{tab:cross_script}A) and retargeted trajectory diagnostics on non-Latin and Brahmic layouts (Table~\ref{tab:cross_script}B). On public \texttt{FUTO swipe-5} human trajectories, the shared $1.49\text{ MiB}$ encoder reaches $93.03\%$ Top-1 ($96.57\%$ Top-3 recall; $97.30\%$ in-vocab Top-3) on sealed-split 27-key Spanish and $92.22\%$ Top-1 ($96.76\%$ Top-3; $98.51\%$ in-vocab Top-3) on French AZERTY, where 3-gram context adds $5.83\text{ pp}$ over context-free Top-1, consistent with resolving homophonous French verb and noun endings. On German, which was excluded from encoder training, the unmodified weights achieve $88.56\%$ overall ($92.19\%$ in-vocab) Top-1 and $97.69\%$ in-vocab Top-3 recall on 26-key QWERTZ ($N=1,399$). On the 11-column 29-key German umlaut layout with dedicated \texttt{\"a}, \texttt{\"o}, and \texttt{\"u} keys ($N=2,527$), the same weights reach $85.67\%$ overall ($89.28\%$ in-vocab) Top-1 and $95.22\%$ in-vocab Top-3 recall.

Because no public human swipe dataset exists for Cyrillic, Arabic, or Brahmic scripts, Table~\ref{tab:cross_script}B evaluates sequential words in held-out \texttt{Universal Dependencies} test sentences~\cite{nivre2020ud} by retargeting held-out \texttt{FUTO test.jsonl} human donor traces (matching each word to the closest of $256$ equal-length human trajectories in $[0,1]^2$ and warping via monotonic dynamic programming to retain landing/lift scatter and corner rounding). Checked on English \texttt{UD} (\texttt{en\_ewt}), this protocol yields $93.20\%$ Top-1 and $98.38\%$ in-vocab Top-3, within $0.2$--$0.5\text{ pp}$ of real human \texttt{test.jsonl} ($93.03\%$ Top-1 / $98.90\%$ in-vocab Top-3).

On 48-key Hindi Devanagari (\texttt{hi\_hdtb}, 80-symbol 1-byte pack, $98.60\%$ in-vocab), narrow $1/12$-width columns do not collapse candidate recall: the unshifted 48-key $12{\times}4$ grid reaches $94.67\%$ overall ($96.01\%$ in-vocab) Top-3 recall and $85.33\%$ overall ($86.55\%$ in-vocab) Top-1, close to the 30-key Shift-folded grid ($94.80\%$ Top-3, $85.93\%$ Top-1). Over $96\%$ of in-vocabulary targets enter the 3-slot candidate bar; the $9.34\text{ pp}$ gap to Top-1 likely reflects ranking competition among spatially adjacent \emph{m\=atr\=a} signs and dental/retroflex stops, where 3-gram rescoring already adds $6.40\text{ pp}$ ($78.93\% \to 85.33\%$).

On Tamil (\texttt{ta\_ttb}), overall Top-1 is lower ($69.46\%$), whereas in-vocabulary Top-3 recall reaches $95.47\%$ and in-vocabulary Top-1 reaches $87.27\%$ (comparable to Bengali's $97.05\%$ / $86.92\%$ across the $95.47\%$--$97.05\%$ Brahmic in-vocab Top-3 range). The gap between overall and in-vocabulary accuracy suggests that lexical coverage ($79.59\%$ in-vocab) is a major limitation for Tamil in this evaluation. Russian 31-key Cyrillic reaches $94.35\%$ in-vocab Top-3 ($85.78\%$ in-vocab Top-1), while lower accuracy on 31-key Arabic RTL ($87.80\%$ in-vocab Top-3, $74.54\%$ in-vocab Top-1; $+4.87\text{ pp}$ overall and $+5.56\text{ pp}$ in-vocab LM gain from $68.98\% \to 74.54\%$) may reflect consonantal homographs from unvocalized short vowels and attached proclitics.

\subsection{Latency, Layout Scaling, and Cold-Start Profile}

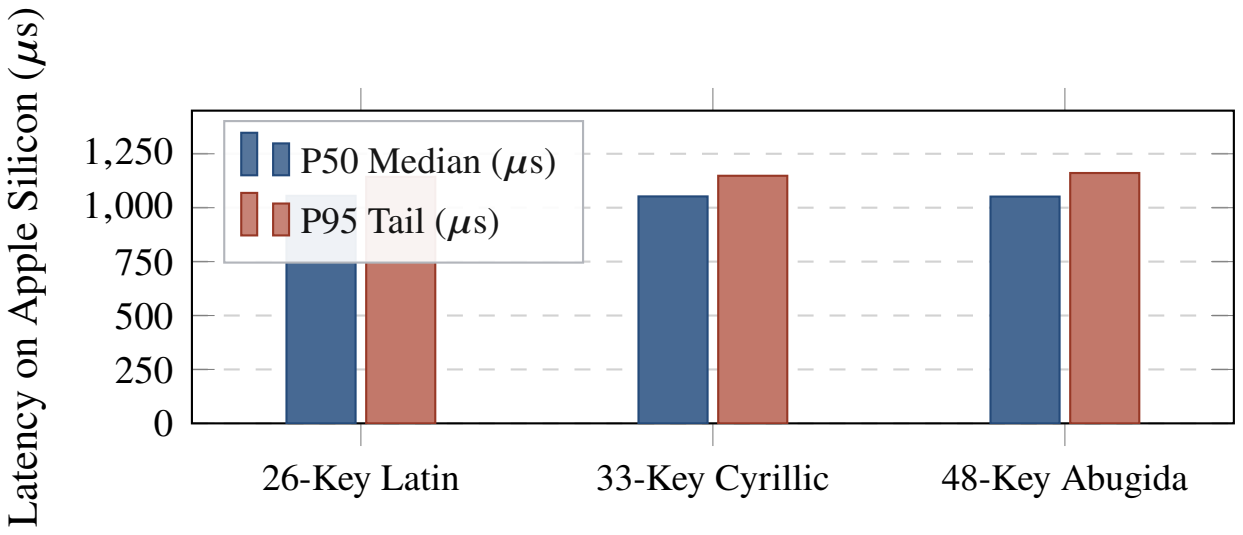
\begin{figure}[t]
\centering
\begin{tikzpicture}
\begin{axis}[
    ybar,
    bar width=13pt,
    width=0.96\columnwidth,
    height=3.65cm,
    ylabel={\footnotesize Latency on Apple Silicon ($\mu$s)},
    symbolic x coords={26-Key Latin, 33-Key Cyrillic, 48-Key Abugida},
    xtick=data,
    ymin=0, ymax=1450,
    ytick={0,250,500,750,1000,1250},
    ymajorgrids=true,
    grid style={dashed, gray!35},
    tick label style={font=\scriptsize},
    legend style={font=\scriptsize, at={(0.03,0.97)}, anchor=north west, draw=ash!50, fill=white, fill opacity=0.92, cells={anchor=west}},
    enlarge x limits=0.24
]
  \addplot[fill=steelblue!85, draw=steelblue!95!black] coordinates {
    (26-Key Latin, 1054.9) (33-Key Cyrillic, 1052.3) (48-Key Abugida, 1051.5)
  };
  \addlegendentry{P50 Median ($\mu$s)}

  \addplot[fill=brick!70, draw=brick!90!black] coordinates {
    (26-Key Latin, 1142.9) (33-Key Cyrillic, 1148.0) (48-Key Abugida, 1160.8)
  };
  \addlegendentry{P95 Tail ($\mu$s)}
\end{axis}
\end{tikzpicture}
\caption{Encoder and 2D cosine projection latency ($\mu\text{s}$) on Apple Silicon as layout density scales from 26 keys (Latin) to 33 keys (Cyrillic) and 48 keys (Brahmic abugidas). Because the convolutional trunk computes $M \times M$ spectral coefficients once per frame independent of $K$, median latency stays flat at ${\sim}1.05\text{ ms}$.}
\label{fig:layout_scale}
\end{figure}

\begin{table}[t]
\centering
\caption{Apple Silicon stage latency, memory footprint, and cold-start validation profile.}
\label{tab:latency}
\resizebox{\columnwidth}{!}{%
\begin{tabular}{@{}lrrr@{}}
\toprule
\textbf{Runtime Operation / Stage} & \textbf{\texttt{mmap} / Cost} & \textbf{P50} & \textbf{P95} \\
\midrule
\multicolumn{4}{@{}l}{\emph{A. Continuous Neural Swipe Breakdown (per gesture)}} \\
Arc-Length Resampling                      & $0\text{ KiB}$   & $0.33\,\mu\text{s}$ & $0.50\,\mu\text{s}$ \\
\texttt{FP16} NEON Encoder + 2D Cosine Basis & $1.49\text{ MiB}$ & $1.05\text{ ms}$    & $1.14\text{ ms}$ \\
\texttt{mmap} Key-Path Trie CTC Beam ($210\text{K}$ nodes) & $3.14\text{ MiB}$ & $0.18\text{ ms}$ & $0.28\text{ ms}$ \\
3-gram LM Rescoring, Geometry Fit \& Casing & Shared \texttt{mmap} LM & $0.42\text{ ms}$ & $2.48\text{ ms}$ \\
End-to-End Swipe Decoding Total            & $<280\text{ KiB}$ dirty & $\mathbf{1.65\text{ ms}}$ & $\mathbf{3.90\text{ ms}}$ \\
\midrule
\multicolumn{4}{@{}l}{\emph{B. Spatial-Bayesian Tap \& Cold-Start Asset Validation}} \\
Per-Tap Spatial-Bayesian Pareto Search     & $<320\text{ KiB}$ dirty & $\mathbf{0.18\text{ ms}}$ & $<5.00\text{ ms}^\dagger$ \\
Full Cold-Start SHA-256 + Bounds Scan ($4.63\text{ MiB}$) & Full file read & $23.68\text{ ms}$ & $26.40\text{ ms}$ \\
\textbf{Install-Receipt Cold-Start Bind}   & Metadata \texttt{stat} & $\mathbf{1.58\,\mu\text{s}}$ & $\mathbf{2.42\,\mu\text{s}}$ \\
\bottomrule
\multicolumn{4}{@{}l}{\scriptsize $^\dagger$Capped by per-keystroke microsecond wall-clock circuit breaker.}
\end{tabular}%
}
\end{table}

\begin{table*}[t]
\centering
\caption{Mutually exclusive script-family partition of the single zero-copy language-pack engine across 91 natural languages, 96 compiled language packs (105 dictionary modes including 9 in-pack \texttt{*-abc} Roman transliteration modes), and 180 user-selectable layouts.}
\label{tab:coverage}
\resizebox{\textwidth}{!}{%
\begin{tabular}{@{}lrrlll@{}}
\toprule
\textbf{Primary Script Family} & \textbf{Langs} & \textbf{Packs (Modes)} & \textbf{Layouts (Keys)} & \textbf{1-Byte Pack Alphabet} & \textbf{Active Decoding Capabilities} \\
\midrule
Latin \& Switch-Free Bilingual$^\dagger$ & $48$ & $49$ ($49$) & $117$ ($26$--$32$) & $26$--$93$ symbols (\texttt{vi}=93) & Joint key--spacebar hit, OOV posterior, dual-session routing, 2D CTC swipe \\
Cyrillic, Greek \& Georgian    & $13$ & $13$ ($13$) & $15$ ($25$--$40$)  & $25$--$42$ non-ASCII symbols        & Zone offset calibration, Pareto trie beam, layout-conditioned CTC swipe \\
Right-to-Left (RTL)            & $4$  & $4$ ($5$)   & $7$ ($26$--$32$)   & $27$--$46$ non-ASCII symbols        & Spatial-Bayesian tap, shared-LM Urdu \texttt{abc} transliteration, 2D CTC swipe \\
South Asian Brahmic \& Indigenous$^\ddagger$ & $22$ & $26$ ($34$) & $36$ ($18$--$31$/$48$) & $36$--$90$ non-ASCII (\texttt{ks}=90) & Multi-codepoint ligature expansion, 8 shared-LM \texttt{abc} modes, CTC swipe \\
SE Asian Scriptio Continua     & $4$  & $4$ ($4$)   & $5$ ($28$--$46$)   & $72$--$87$ non-ASCII (\texttt{km}=87) & Zero-width strip, Unicode scalar-aligned unspaced replacement, 3-gram prediction \\
\midrule
\textbf{Total Unified Runtime} & $\mathbf{91}$ & $\mathbf{96}$ ($\mathbf{105}$) & $\mathbf{180}$ ($62$ matrices) & \textbf{$\le 96$-symbol 1B ceiling} & \textbf{Single compiled C++ core, $<320\text{ KiB}$ dirty RAM, \texttt{byte\_diffs == 0}} \\
\bottomrule
\multicolumn{6}{@{}l}{\scriptsize $^\dagger$Includes built-in \texttt{en} and Serbian's dual Latin (\texttt{sr}) + Cyrillic (\texttt{sr-ru}) packs. \ $^\ddagger$Includes dual-script Konkani, Santali (Devanagari + Ol Chiki), Sindhi (Devanagari + Perso-Arabic), Meitei, and Hinglish (\texttt{hi-en}).}
\end{tabular}%
}
\end{table*}

Scaling physical key count by $1.85\times$ from 26-key Latin ($1,054.9\,\mu\text{s}$ P50) to 33-key Cyrillic ($1,052.3\,\mu\text{s}$) and 48-key Brahmic grids ($1,051.5\,\mu\text{s}$) leaves median encoder latency flat at $1.05\text{ ms}$ (Figure~\ref{fig:layout_scale}). Adding arc-length resampling ($0.33\,\mu\text{s}$), key-path CTC search over $210\text{K}$ trie nodes ($0.18\text{ ms}$), and 3-gram rescoring with geometric fit and casing ($0.42\text{ ms}$) brings full swipe decoding to $1.65\text{ ms}$ median latency in $<280\text{ KiB}$ dirty RAM, while per-tap search takes $0.18\text{ ms}$ in $<320\text{ KiB}$ dirty RAM (Table~\ref{tab:latency}). At cold start, hashing just the $4.63\text{ MiB}$ swipe asset pair takes $23.68\text{ ms}$ ($>16.6\text{ ms}$ frame), whereas checking the install receipt takes $1.58\,\mu\text{s}$ ($>10^4\times$ faster).

\subsection{Cross-Script Coverage and Limitations}

Table~\ref{tab:coverage} breaks down the 91 natural languages (96 compiled packs, 105 dictionary modes, and 180 layouts across 62 key matrices) served by the single C++ binary across five mutually exclusive script groups. Throughout every script expansion, canonical \texttt{FP32} backoff ordering held frozen English replay ledgers at zero byte drift (\texttt{byte\_diffs == 0}).

Two limitations remain. First, dropping timestamps trades roughly $1\text{ pp}$ on low-jitter streams (where genuine corner slowdown aids pass-through disambiguation) for invariance to timestamp delivery delays, and does not recover touch coordinates that are dropped entirely during severe system stalls. Second, while retargeted donor trajectories evaluate layout geometry, candidate-bar recall, and LM ranking across 29--48-key non-Latin grids, they do not capture native users' script-specific motor habits on Brahmic and RTL keyboards.

\section{Conclusion}
\label{sec:conclusion}

Touch timing provides useful signal when event delivery is regular, particularly near intended corner keys. Our controlled experiments show that this advantage disappears under high natural timestamp jitter and reverses under an injected $80\text{ ms}$ UI stall. Arc-length resampling offers a practical trade-off for mobile keyboards operating under variable event-delivery conditions, while pairing a layout-conditioned 2D cosine-basis encoder ($1.49\text{ MiB}$ \texttt{FP16}, $1.65\text{ ms}$ median swipe latency) with a 90-code non-ASCII single-byte pack runtime supports 91 languages within $320\text{ KiB}$ of dirty RAM. Across cross-layout and retargeted cross-script evaluations, the shared encoder transfers without language-specific retraining to regional Latin keyboards and 48-key Hindi Devanagari. For Tamil, the gap between overall and in-vocabulary accuracy suggests that subword or suffix lexical coverage deserves further investigation, alongside collecting native-user swipe datasets for Brahmic and right-to-left scripts.

\bibliographystyle{unsrt}
\bibliography{references}

\end{document}